\documentclass{vgtc}                 

\onlineid{0}

\vgtccategory{Technical Paper}

\graphicspath{{figures/}{pictures/}{images/}{./}}
\usepackage{microtype}
\usepackage{times}                     
\usepackage{booktabs}
\usepackage{tikz}
\usepackage{url}
\usetikzlibrary{arrows.meta,positioning,fit,calc}
\usepackage{mathptmx}                  

\vgtcinsertpkg

\title{Towards AI-Driven High-Fidelity Virtual Colonoscopy through Accurate Colon Lumen Segmentation
}

\author{Inês Faria\thanks{e-mail: ines.sofia.faria@tecnico.ulisboa.pt}\\ %
         \parbox{1.6in}{\scriptsize \centering Instituto Superior Técnico, Universidade de Lisboa, Portugal} %
  \and Guanqi Cheng\thanks{e-mail: Guanqi.Cheng@student.uts.edu.au}\\ %
      \parbox{1.6in}{\scriptsize \centering Data Science Institute, University of Technology Sydney, Australia} \vspace{0.1cm}
  \and Nancy Adams\thanks{e-mail: nanadams@unmc.edu}\\ %
      \parbox{1.6in}{\scriptsize \centering Nebraska University, United States of America}
  \and Zaharudin Bin Haron\thanks{e-mail: drzaharudin@nci.gov.my}\\ %
      \parbox{1.6in}{\scriptsize \centering National Cancer Institute Putrajay, Malaysia}
  \and Ezequiel Zorzal\thanks{e-mail: ezorzal@unifesp.br}\\ %
      \parbox{1.6in}{\scriptsize \centering Universidade Federal de São Paulo, São José dos Campos, Brazil}
  \and Mukesh Prasad\thanks{e-mail: mukesh.prasad@uts.edu.au}\\ %
      \parbox{1.6in}{\scriptsize \centering School of Computer Science, University of Technology Sydney, Australia} \vspace{0.1cm}
  \and Monika Sonu\thanks{e-mail: monika@healthinnovationtoolbox.company}\\ %
      \parbox{1.6in}{\scriptsize \centering NPD HealthInnovation Toolbox, India}
  \and Joaquim Jorge\thanks{e-mail: jorgej@tecnico.ulisboa.pt}\\ %
      \parbox{1.6in}{\scriptsize \centering Instituto Superior Técnico, Universidade de Lisboa, Portugal}
  \and Catarina Moreira\thanks{e-mail: catarina.pintomoreira@uts.edu.au}\\ %
      \parbox{1.6in}{\scriptsize \centering Data Science Institute, University of Technology Sydney, Australia}
}

\teaser{
\includegraphics[width=\textwidth]{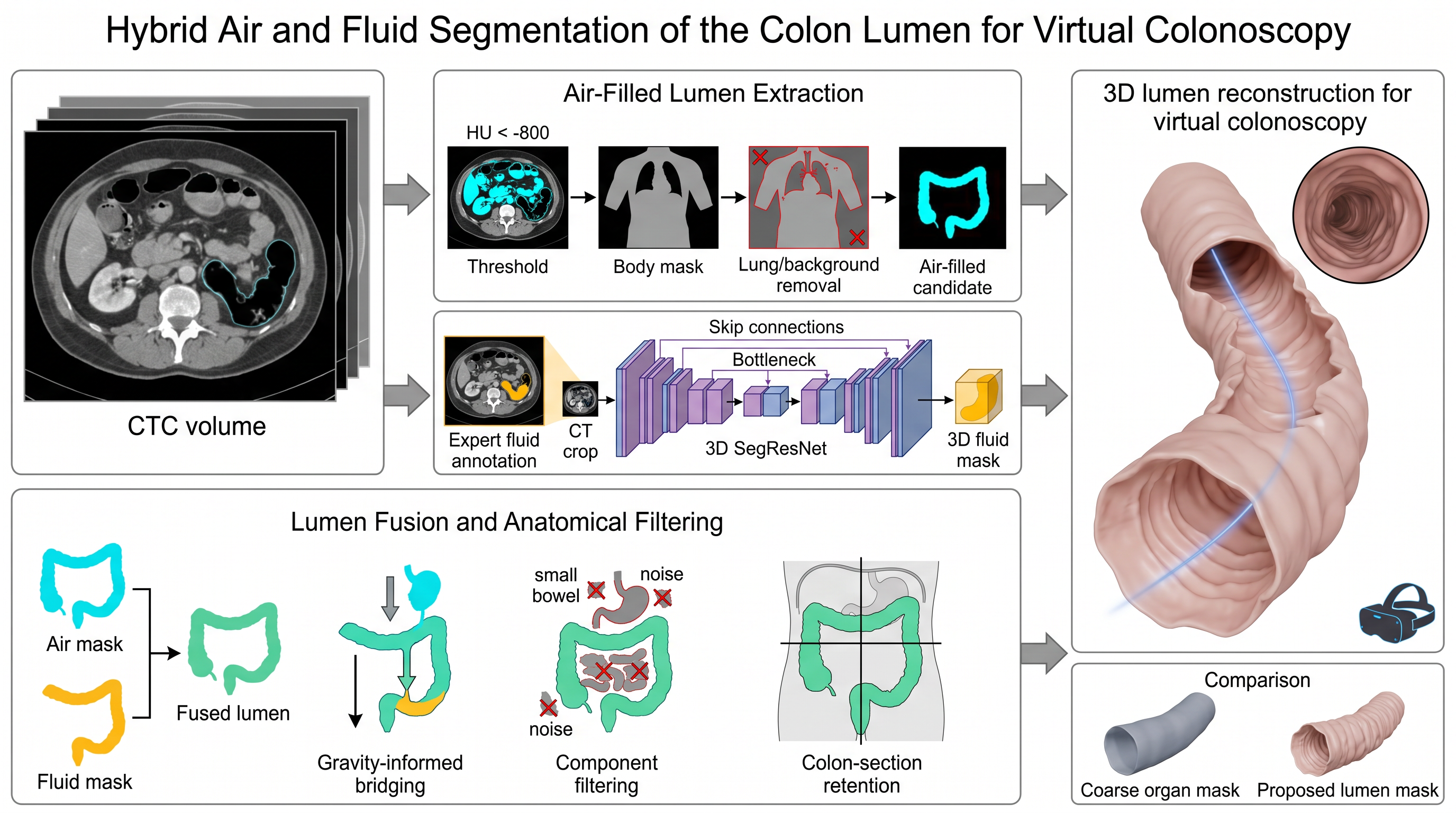}
  \caption{The proposed hybrid pipeline segments the colon lumen from a CTC volume in three stages: air-filled lumen extraction via intensity thresholding, residual fluid segmentation with a 3D SegResNet, and lumen fusion with anatomical filtering (gravity-informed bridging, component filtering, and colon-section retention). The fused mask yields a 3D reconstruction that retains haustral folds and fine luminal detail, in contrast to the smooth surfaces produced by general-purpose organ segmentation, providing a suitable basis for virtual colonoscopy and medical XR applications.}
  \label{fig:visual-abstract}
}

\abstract{
High-fidelity virtual colonoscopy requires anatomically accurate three-dimensional reconstruction of the colonic lumen from Computed Tomography Colonography (CTC). General-purpose segmentation models, and the public resources on which they are trained, have predominantly provided coarse organ-level delineations that, despite high volumetric overlap, omit the fine surface detail, such as haustral folds, required for immersive endoluminal inspection, rendering them of limited use for extended reality (XR) applications. To our knowledge, this is among the first works to characterize and quantify this gap between organ-level and lumen-level segmentation specifically for medical XR. We present a hybrid framework, automated at inference, that combines intensity-based extraction of air-filled regions with deep learning-based segmentation of residual fluid, followed by anatomically informed post-processing that fuses the two into a coherent lumen reconstruction. Reference lumen masks were produced for 60 CTC scans from the public TCIA archive and validated by a radiologist and an anatomist. On a held-out test set of 10 scans from patients unseen during training, the method achieves a Dice score of 99.2\%, an HD95 of 1.1 mm, and an ASSD of 0.2 mm, substantially outperforming TotalSegmentator and MONAI Auto3DSeg run with their default pretrained models, while preserving the fine structures essential for immersive navigation. These results suggest a foundation for immersive XR applications in colorectal screening, education, and computer-assisted diagnosis, whose navigational and diagnostic benefits remain to be evaluated in user studies.
} 


\begin{document}
\firstsection{Introduction}

\maketitle

Colorectal cancer (CRC) remains one of the most prevalent and deadly cancers worldwide \cite{Tu_et_al_2026}, with over 1.9 million new diagnoses and 930,000 deaths reported in 2020 and annual incidence projected to reach 3.2 million cases by 2040 \cite{who2023colorectal}. Despite this substantial burden, CRC is among the cancers with the greatest potential for prevention and treatment when detected early through routine screening \cite{Zheng_et_al_2023}, since it develops over several years from precancerous adenomatous polyps \cite{Nguyen_et_al_2020}, offering a valuable window in which screening can identify and remove lesions before malignant transformation.

Optical colonoscopy remains the reference standard for CRC screening, but it is invasive, resource-intensive, and constrained by the limited availability of trained specialists \cite{Cadi_et_al_2025}. This has motivated Computed Tomography Colonography (CTC) as a minimally invasive alternative that visualizes the colon without optical insertion \cite{Ayari_et_al_2025}, and, building on it, virtual colonoscopy (VC), which reconstructs the internal surface of the colon in three dimensions from CTC data and renders it from the perspective of a virtual observer moving along the colonic centerline, enabling intuitive navigation of the lumen without physical insertion \cite{halligan1999vc,Utano2025,Chang2018}. Immersive virtual reality (VR) and, more broadly, extended reality (XR) extend this further, enhancing spatial understanding of complex anatomy through interactive, embodied visualization, and making the quality of the underlying colonic reconstruction central to their clinical value \cite{Serras_et_al_2023,Paulo2018,Paulo2022}.

Realizing this potential, however, is constrained by how the colon is segmented from CTC. Manual delineation is technically demanding, time-consuming, and susceptible to inter-observer variability \cite{Obaro_et_al_2019, Bortz_et_al_2023}, while existing automated VC approaches face several persistent limitations: (1)~many pipelines require thorough bowel preparation and fecal tagging to enable reliable segmentation, adding to patient burden; (2)~reconstruction pipelines remain largely manual or heavily model-dependent, limiting scalability; (3)~the field lacks a unified benchmark and standardized evaluation, which constrains objective and reproducible comparison across methods; and (4)~general-purpose segmentation models, though accurate by volumetric measures, produce masks that omit fine surface detail such as the haustral folds, the transverse mucosal ridges that divide the colon into sacculations and serve as the principal surface landmarks during endoluminal inspection; this endoluminal limitation has been largely overlooked and renders their reconstructions of limited use for immersive XR and computer-aided polyp identification.

\begin{figure*}[t]
\centerline{\includegraphics[width=0.8\textwidth]{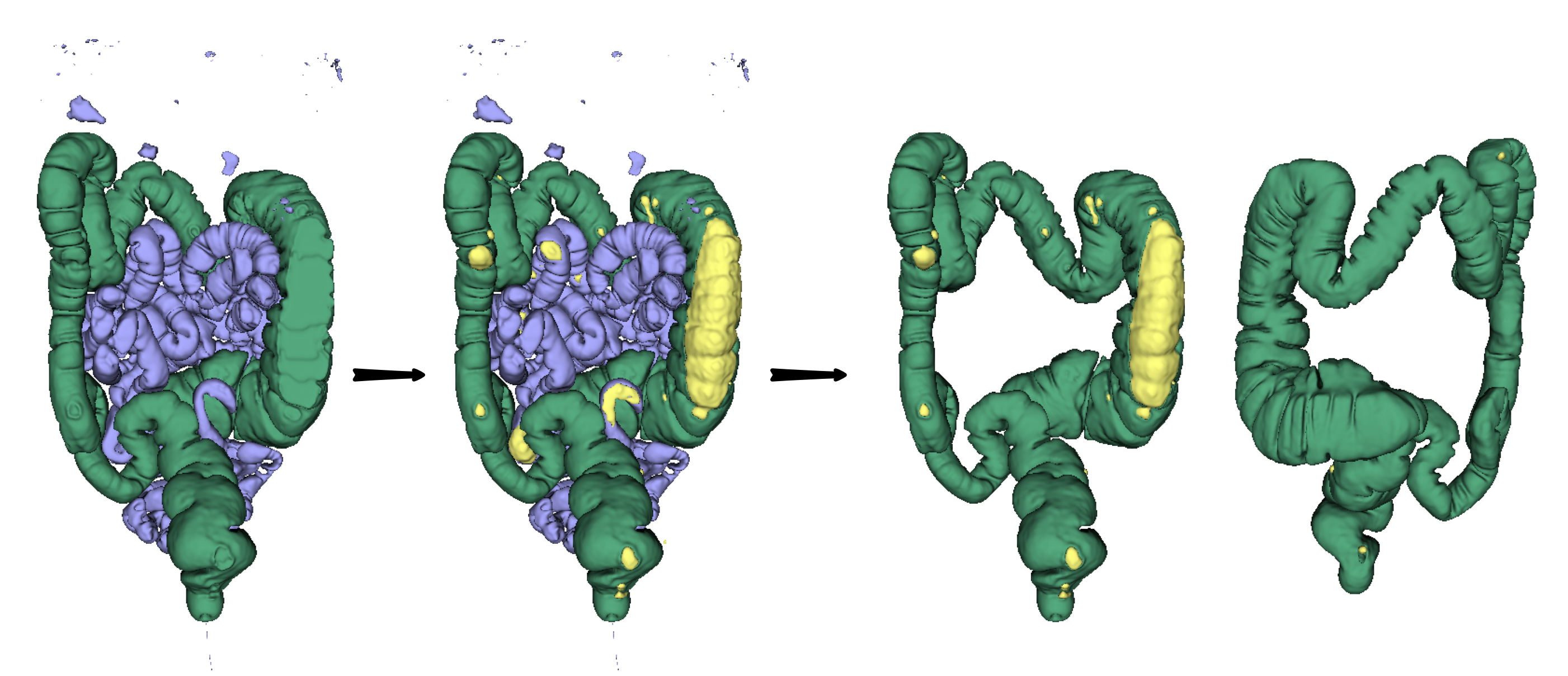}}
\caption{Overview of the proposed lumen segmentation workflow. Left: air-filled lumen candidates (green) obtained via intensity thresholding. Middle: residual fluid candidates (yellow) obtained from the trained 3D SegResNet model. Right: final colon lumen segmentation after post-processing for fluid-to-gas bridging and anatomical filtering. The same colour convention is used throughout the paper: green denotes air-filled lumen, yellow denotes fluid-filled lumen.}
\label{fig:framework}
\end{figure*}

The last of these limitations is the most consequential for immersive applications, since the effectiveness of VC depends fundamentally on the quality of the underlying anatomical reconstruction, and thus on accurate segmentation of the colonic lumen. Incomplete or noisy segmentations directly degrade the reconstructed 3D surface and reduce the usability of the virtual environment. Yet colon-specific segmentation remains underexplored, largely because robust model development depends on large, difficult to acquire, well-annotated datasets. Existing approaches often rely on heterogeneous or private datasets \cite{Devi_Radhakrishnan_2015}, limiting reproducibility, while publicly available resources have predominantly provided coarse organ-level annotations \cite{Wasserthal_et_al_2023} rather than the precise lumen delineation required for VC. The bottleneck is therefore one of annotation rather than of imaging: public archives such as the TCIA CTC collection \cite{Smith_et_al_2015} contain large numbers of CTC volumes but no lumen-level reference masks, and only very recently has a public set of CTC-derived colon segmentations become available \cite{Finocchiaro2026} (Section~\ref{sec:related}). We therefore build expert-validated lumen annotations on top of public images rather than introducing a new private cohort.

To address this gap, we present a hybrid framework for accurate colon lumen segmentation in CTC, together with an expert-validated dataset and a benchmark for objective evaluation. The proposed method combines intensity-based extraction of air-filled colon regions with deep learning-based segmentation of residual fluid, followed by anatomically informed post-processing that fuses the two into a coherent lumen mask suitable for high-fidelity three-dimensional reconstruction (Fig.~\ref{fig:visual-abstract}). The dataset is derived from a subset of the publicly available TCIA CTC collection, with reference masks reviewed by a radiologist and an anatomist, and is used to benchmark the proposed method against the widely used TotalSegmentator and MONAI Auto3DSeg frameworks. On an independent test set, the method preserves fine anatomical detail essential for virtual navigation while substantially outperforming both baselines on boundary-based metrics. In summary, this work makes the following contributions:
\begin{itemize}
\renewcommand\labelitemi{}
\setlength{\leftmargin}{-10pt}
    \item \textbf{A hybrid colon lumen segmentation framework,} automated at inference, that combines intensity-based air segmentation with a dedicated deep learning fluid-detection model, producing reconstructions with well-defined haustral folds suitable for immersive virtual colonoscopy and medical XR applications.
    \item \textbf{An expert-validated dataset} of colon lumen masks derived from a subset of the public TCIA CTC collection, which we intend to release publicly. It complements the recently released public colon segmentations of Finocchiaro et al.~\cite{Finocchiaro2026} with cases in which the lumen is interrupted by residual fluid or by collapsed segments, which that release excludes.
    \item \textbf{A unified benchmark} comparing the proposed method against widely used general-purpose segmentation frameworks, including TotalSegmentator and MONAI Auto3DSeg.
\end{itemize}

\section{Related Work}\label{sec:related}

Despite recent advances in deep learning-based medical image segmentation across a wide range of applications \cite{Liu_et_al_2024}, colon segmentation remains a technically demanding task. This difficulty arises from the colon’s long, tortuous geometry and its substantial variability in shape, length, and anatomical position across patients. In addition, pathological conditions such as polyps, tumors, and diverticula can further alter local morphology, increasing structural heterogeneity. Collapsed bowel segments and residual intraluminal fluid add another layer of complexity, particularly under minimal or non-contrast bowel preparation protocols, where intensity overlaps between colonic walls and intraluminal contents can reduce boundary visibility and increase ambiguity in lumen delineation \cite{Bortz_et_al_2023}.

Conventional colon segmentation approaches often rely on handcrafted features, intensity thresholding, region-growing techniques, or anatomical priors \cite{Devi_Radhakrishnan_2015}. While these methods can perform adequately under controlled conditions, they are highly sensitive to variations in patient anatomy, bowel preparation quality, image noise, and acquisition protocols, which significantly limits their robustness and generalizability across diverse clinical datasets. 

While AI-based frameworks such as MONAI \cite{Cardoso_et_al_2022} and TotalSegmentator \cite{Wasserthal_et_al_2023} have achieved strong performance across multiple anatomical structures, their performance, robustness, and clinical applicability in colon segmentation remain limited by the lack of high-resolution, colon-specific annotated datasets. In particular, both approaches are primarily trained on coarse, organ-level annotations that do not provide precise lumen delineation, which is essential for accurate 3D reconstruction and virtual colonoscopy applications. This limitation further restricts model development, reduces generalization, and hinders objective and reproducible evaluation of segmentation performance.

The closest prior work is that of Finocchiaro et al.~\cite{Finocchiaro2026}, who released 435 colons segmented from the same TCIA archive we use, the first such dataset to be made public. Their approach also pairs intensity thresholding for gas with a learned model for fluid, but it is semi-automatic: the gas mask is grown outward from a single automatically placed seed, so it can follow only an uninterrupted path of gas, and the masks are afterwards reviewed and corrected by hand. Our pipeline requires neither a connected gas path nor manual correction. What no previous work quantifies, and what we address here, is how much endoluminal detail is lost when a general-purpose organ segmentation is used in place of a lumen segmentation.

\section{Hybrid Air and Fluid Segmentation of the Colon Lumen}~\label{sec:methods}

To develop a high-resolution, fully automated colon segmentation method, we propose a hybrid framework combining traditional image processing for intensity-based segmentation of air-filled colon regions and deep learning for the detection of fecal-fluid regions, which require better adaptation to appearance variability (Fig. \ref{fig:framework}).

Air-filled colon candidate regions are first extracted by thresholding voxels with CT attenuation values below $-800$ HU. The complementary non-air region is used to approximate the body mask, which is refined through morphological operations and slice-wise hole filling to preserve volumetric continuity. Air voxels are then restricted to this mask to isolate intra-body air compartments and exclude background air. Finally, lung air regions are identified from connected components in the most superior axial slice. The superior–inferior axis is inferred from air distribution at the ends of the volume, and the lung-associated components are removed. Air is segmented by thresholding rather than by learning: its attenuation is unambiguous, so the task is straightforward. A learned model would add complexity without improving accuracy, and the resampling it requires would blur the fine boundary detail that thresholding preserves.

Unlike air, residual fluid shows variable attenuation and irregular spatial distribution, making it difficult to detect using thresholding alone. To model this variability, we annotated residual fluid regions in 3D Slicer using the \emph{Grow from Seeds} tool and trained a 3D SegResNet model \cite{Myronenko18SegResNet} using MONAI and PyTorch. Training used DiceCE loss and the AdamW optimizer with cosine annealing, along with spatial and intensity augmentations. Volumes were resampled to 1.5 \(\times\) 1.5 \(\times\) 2.0 mm and cropped to 128 \(\times\) 128 \(\times\) 128 voxels after intensity normalization. We use the SegResNet implementation distributed with MONAI without modification. It is an encoder-decoder network with residual blocks and remains a standard baseline for volumetric segmentation, well suited to a small-data task with a single foreground class. Architecture search was not an objective of this study.

\begin{figure}[htbp]
\centerline{\includegraphics[width=\columnwidth]{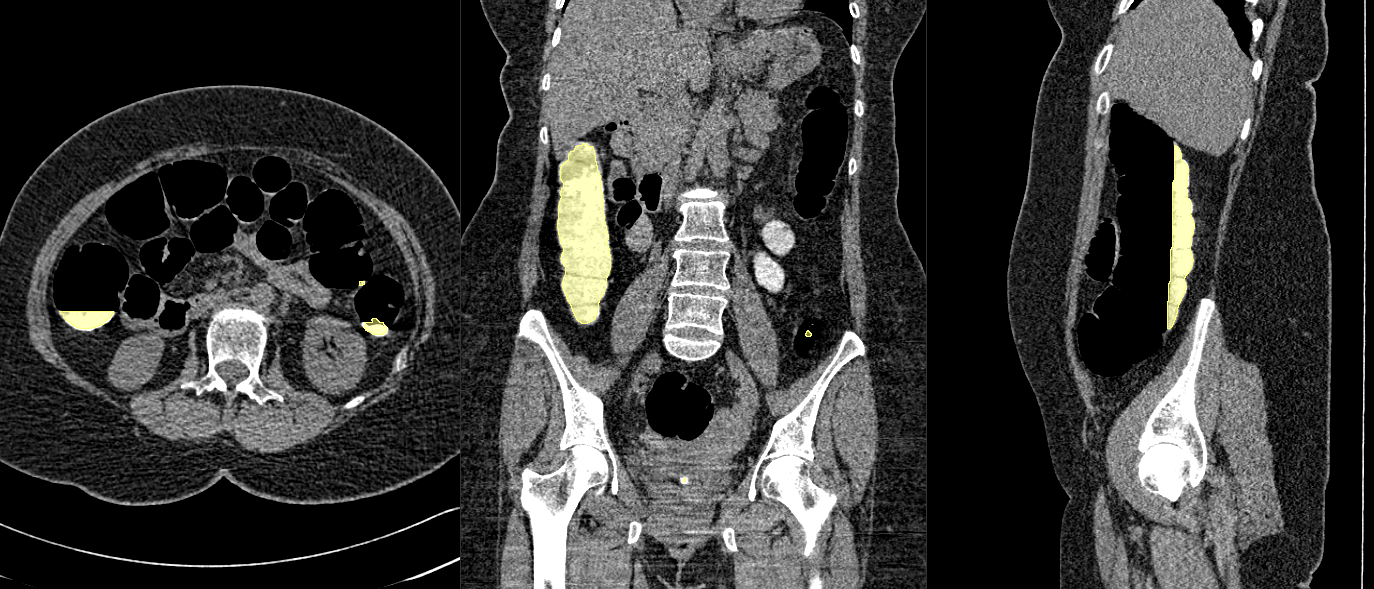}}
\caption{Example of residual fluid annotation (yellow) performed in 3D Slicer, along axial, transversal and longitudinal slices. Residual fluid tends to accumulate in the direction of gravity.}
\label{fig:annotation_ex}
\end{figure}

Following segmentation, candidate fluid and air-filled colon lumen regions were combined into a single, anatomically coherent lumen mask. Fluid components were identified via 26-connected component labeling and filtered accordingly; gas components with a volume below 2000 mm³ were excluded. The direction of connection between fluid and gas regions was estimated via majority voting on the anterior–posterior position of gas components relative to each fluid component, a criterion motivated by the tendency of fluid to accumulate in the direction of gravity (Fig. \ref{fig:annotation_ex}). Each fluid component was subsequently linked to its closest valid gas correspondence along the estimated direction, subject to a maximum distance of 3 mm; components lacking a valid connection within this constraint were excluded from further analysis. The resulting connection regions were smoothed to mitigate discretization artifacts introduced during mask fusion. Finally, to exclude gas originating from the small bowel or stomach while maintaining robustness to collapsed colonic segments, the body region was partitioned into three sections along both the axial and lateral axes. The most inferior component, corresponding to the rectum, 
was retained, together with the most anterior components within the left-mid and right-mid lateral thirds, corresponding to the ascending and descending colon, respectively.

\section{Experimental Setup}
This section describes the dataset, implementation details, and evaluation metrics used to benchmark the proposed method.
\subsection{Dataset}
\begin{figure}[bp]
\centerline{\includegraphics[width=0.9\columnwidth]{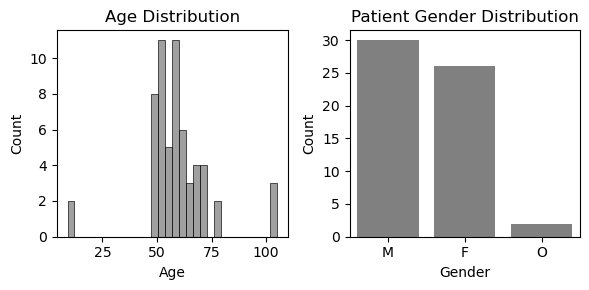}}
\caption{Age (left) and sex (right) distributions of the dataset.}
\label{fig:data_dist}
\end{figure}

We use the publicly available CTC dataset from The Cancer Imaging Archive (TCIA) \cite{Smith_et_al_2015}, from which we randomly selected 60 CT volumes acquired from 36 patients, comprising a roughly equal number of supine and prone acquisitions. Of these, 13 scans exhibited inadequate fecal tagging and were retained deliberately to evaluate robustness under realistic, suboptimal preparation conditions. All volumes have an in-plane matrix of 512 $\times$ 512 pixels and an approximate slice thickness of 1 mm. Polyps were identified in 6 of the 60 scans, 4 in the training partition and 2 in the test partition, so the held-out evaluation includes pathological as well as normal colons. Patient age and sex distributions are summarized in Fig.~\ref{fig:data_dist}.

All reference lumen masks were segmented manually in 3D Slicer by the first author, without reference to the pipeline output, following a protocol learned by observing a reference segmentation performed by a radiologist, who was consulted whenever a case was ambiguous. Ten of the masks were additionally reviewed by an anatomist, who confirmed their anatomical correctness with only minor comments. For the fluid detection model, the volumes were partitioned into 50 for training and 10 for testing. The split was performed at the patient level, so that no patient contributed scans to both partitions, avoiding data leakage between training and evaluation.

\subsection{Implementation Details}\label{sec:impl}
The pipeline was implemented in Python using MONAI and PyTorch. The intensity-based air segmentation and the anatomical post-processing rely on standard image-processing operations, while the residual fluid model is a 3D SegResNet \cite{Myronenko18SegResNet}. 

All experiments were run on a workstation with an NVIDIA RTX A5000 GPU (24~GB), an Intel Xeon w7-3565X CPU (32 cores), and 250~GB of RAM, under CUDA 13.0. Training used the DiceCE loss and the AdamW optimizer with cosine annealing for 100 epochs, with a batch size of 1. At inference, the complete pipeline processed a full CT volume in approximately $80.61 \pm 16.35$ seconds.

\textbf{Baselines.} Both baselines were applied off the shelf, using their publicly released pretrained weights with default settings; neither was retrained or fine-tuned on our data. TotalSegmentator \cite{Wasserthal_et_al_2023}  was run with its default task, and its colon label taken as the prediction. For MONAI \cite{Cardoso_et_al_2022} we used the pretrained Auto3DSeg model. 

\subsection{Evaluation}
Segmentation performance was assessed against the reference lumen masks using three complementary metrics: the Dice similarity coefficient, the Average Symmetric Surface Distance (ASSD), and the 95th percentile Hausdorff Distance (HD95). Dice quantifies volumetric overlap and serves as a general indicator of segmentation accuracy, while ASSD and HD95 are surface-based measures computed between the predicted and reference lumen boundaries: ASSD reflects overall geometric agreement, and HD95 captures larger boundary deviations while remaining robust to extreme outliers. 

We emphasize the boundary-based metrics because they track the fidelity of the reconstructed surface, rather than volumetric overlap, which is the quantity of interest in this study. Surface geometry is also the property on which the clinically actionable descriptors of a lesion depend, since polyp size and morphology are read from the colonic wall; this study evaluates reconstruction fidelity and not clinical outcomes.
    
All metrics are computed on the complete fused lumen, comprising both air-filled regions and residual-fluid pockets; the latter constitute the most challenging component of the segmentation and are not recoverable by simple thresholding, so their inclusion in the evaluated mask is what makes the reported performance a meaningful test of the full pipeline rather than of air segmentation alone.

\section{Results}
This section reports quantitative segmentation performance and qualitative reconstruction quality for virtual colonoscopy.

\subsection{Residual Fluid Annotation}

\begin{figure}[tbp]
\centerline{\includegraphics[width=0.9\columnwidth]{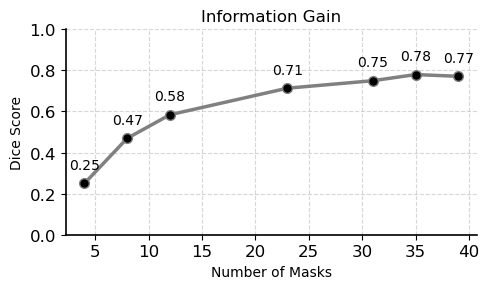}}
\caption{Dice score versus number of annotated CT masks used to train the residual fluid segmentation model (n = 50 total). Each point corresponds to a single training run. Returns diminish beyond approximately 30--35 annotations.}
\label{fig:inf_gain}
\end{figure}

To determine the number of manually annotated cases required for adequate fluid segmentation performance, an information gain curve was constructed by incrementally training the residual fluid segmentation model on increasing subsets of the annotated training data. Fig. \ref{fig:inf_gain} illustrates the resulting Dice score as a function of the number of annotated CT masks used for training, ranging from a minimal subset up to the full set of 50. 

Dice scores increased steadily with the number of annotations up to approximately 30 to 35 cases, beyond which additional annotations yielded diminishing returns. Each point corresponds to a single training run; no repeated seeds or cross-validation were performed, so small differences between adjacent points fall within run-to-run variation and should not be over-interpreted. The trend also suggests that the annotated dataset size used in this study was sufficient to approach the model's performance ceiling for residual fluid segmentation.


\begin{figure*}[h]
\centerline{\includegraphics[width=.8\textwidth]{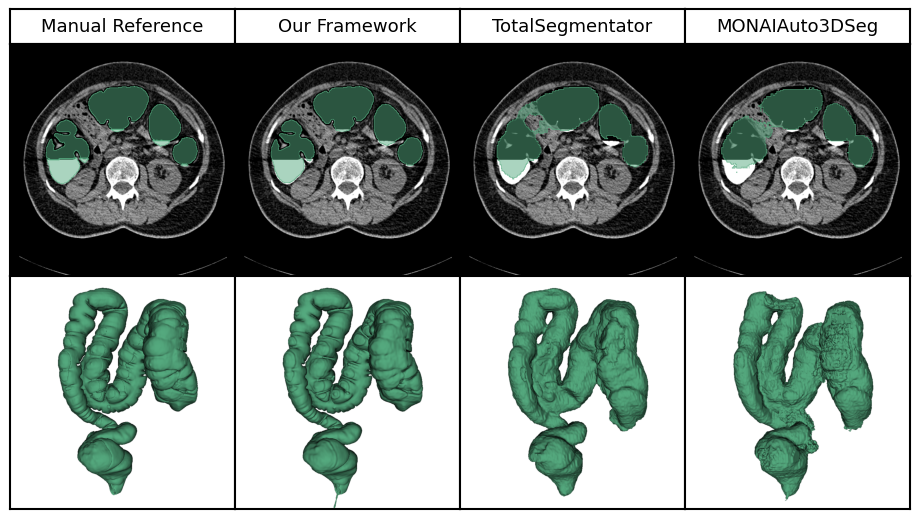}}
\caption{Qualitative comparison of colon lumen segmentation across methods. Representative axial slices (top) and corresponding 3D reconstructions (bottom) are shown for the reference annotation, the proposed method, TotalSegmentator, and MONAI Auto3DSeg.}
\label{fig:meshes}
\end{figure*}

\subsection{Segmentation Results}

Segmentation performance is reported in Table~\ref{tab1} for a held-out test set of 10 CT scans from distinct patients, none of whom contributed scans to the training partition. Both baselines used their released pretrained models and default settings, without fine-tuning on this dataset. The proposed method achieved a mean Dice score of 99.2\% ± 0.4, substantially outperforming both TotalSegmentator 
(84.3\% ± 6.5) and MONAI Auto3DSeg (82.2\% ± 8.9). Similarly, boundary-based metrics showed marked improvement: mean HD95 was reduced to 1.1 ± 0.5 mm, compared to 22.4 ± 11.6 mm for TotalSegmentator and 22.6 ± 15.5 mm for 
MONAI Auto3DSeg, while mean ASSD was 0.2 ± 0.1 mm versus 4.3 ± 1.7 mm and 5.3 ± 2.6 mm, respectively. In addition to higher mean performance, the proposed method exhibited substantially lower variance across test cases for all three metrics, indicating more consistent segmentation quality across patients compared to both baseline methods.

\begin{table}[tbp]
\caption{Quantitative comparison of segmentation methods on the independent test set (mean $\pm$ 1SD). Best results in bold.}
\label{tab1}
\centering
\setlength{\tabcolsep}{6pt}
\renewcommand{\arraystretch}{1.25}
\begin{tabular}{lccc}
\toprule
\textbf{Metric} & \textbf{Ours} & \textbf{TS} & \textbf{MONAI} \\
\midrule
Dice (\%) $\uparrow$   & $\mathbf{99.2 \pm 0.4}$  & $84.3 \pm 6.5$   & $82.2 \pm 8.9$  \\
HD95 (mm) $\downarrow$ & $\mathbf{1.1 \pm 0.5}$   & $22.4 \pm 11.6$  & $22.6 \pm 15.5$ \\
ASSD (mm) $\downarrow$ & $\mathbf{0.2 \pm 0.1}$   & $4.3 \pm 1.7$    & $5.3 \pm 2.6$   \\
\bottomrule
\end{tabular}
\end{table}

Fig. \ref{fig:meshes} shows representative axial slices alongside 3D reconstructions of the segmented colon lumen for the proposed method, TotalSegmentator, MONAI Auto3DSeg, and the reference annotation. Both TotalSegmentator and MONAI Auto3DSeg produce coarse masks with poor boundary delineation, whereas the proposed method yields anatomically consistent reconstructions with well-defined haustral folds, closely matching the reference segmentation.

\subsection{Analysis of Generated Masks for Medical XR Applications}

\begin{figure*}[t!]
    \centering
    \includegraphics[width=0.9\linewidth]{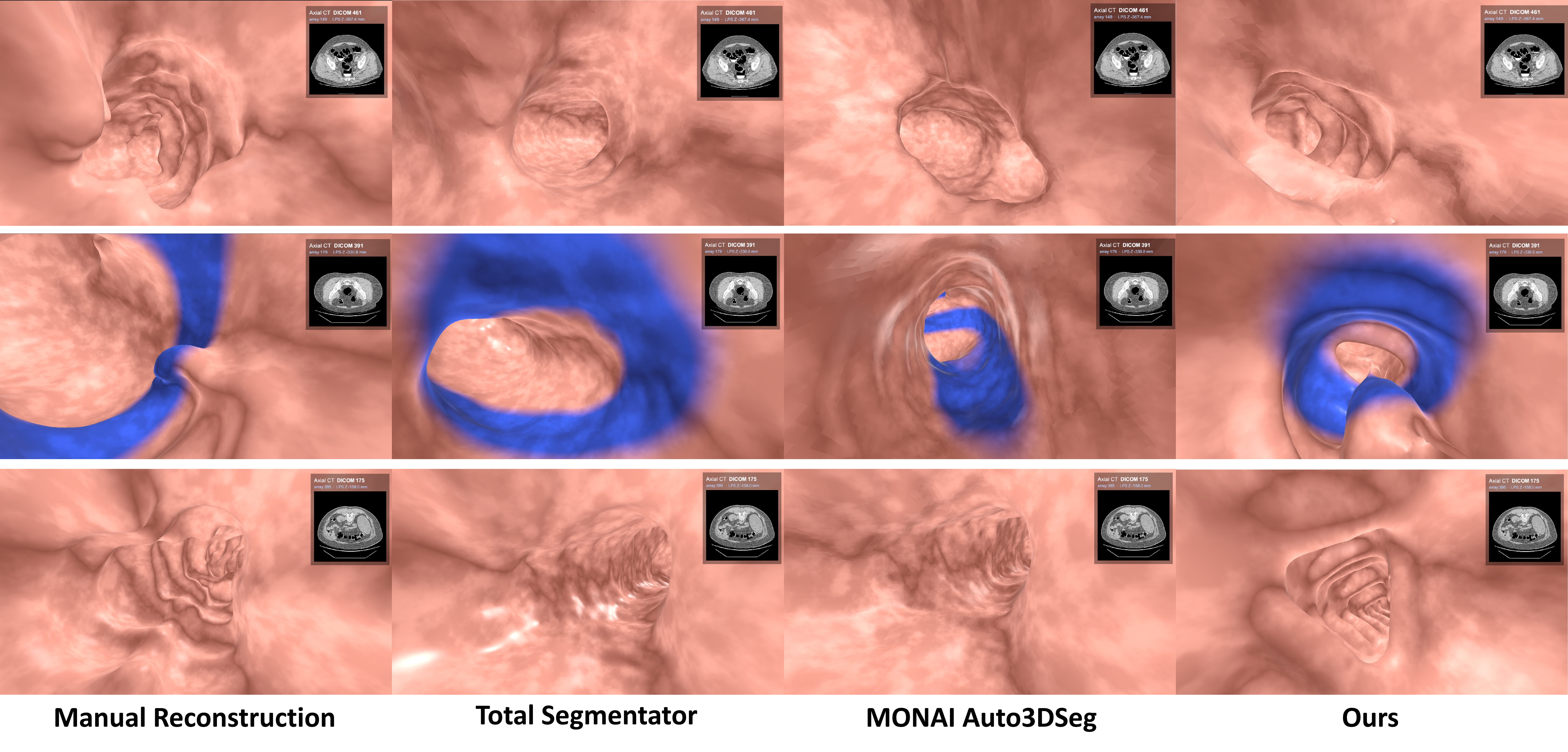}
 \caption{Endoluminal views rendered inside the VR environment for three matched viewpoints (rows) drawn from two CT scans, with the corresponding axial CT slice inset (top right of each panel). Columns show, from left to right, the manual reference, TotalSegmentator, MONAI Auto3DSeg, and the proposed method. \textbf{Top row:} a haustral region in which the manual reference resolves clearly defined folds; TotalSegmentator and MONAI Auto3DSeg produce smooth, featureless surfaces, while the proposed method recovers visible fold structure. \textbf{Middle row:} a viewpoint containing a polyp; the blue overlay is an external locator we added to mark the slice at which the polyp appears and is not an output of any method. The manual reference and the proposed method reconstruct the polyp surface, the latter with some reconstruction artefacts, whereas TotalSegmentator and MONAI Auto3DSeg render only a smooth surface on which the polyp is not resolved. \textbf{Bottom row:} a further haustral region, again showing folds recovered by the manual reference and the proposed method but absent from both baselines, with some residual reconstruction errors visible in the proposed result. Across all three viewpoints, the proposed method recovers substantially more endoluminal detail than the general-purpose baselines, approaching the manual reference while remaining automated at inference.}
    \label{fig:endolumen}
\end{figure*}

For medical XR applications, aggregate overlap and boundary metrics capture only part of what matters. The value of a lumen segmentation for immersive virtual colonoscopy depends on what a clinician sees when navigating the reconstruction from within, where the endoluminal surface itself becomes the interface and the haustral folds act as the landmarks that orient the observer, supply the depth and parallax cues that make embodied navigation intuitive, and form the surface context against which subtle protrusions must be detected. We therefore examined the endoluminal surface detail of the reconstructions produced by each method, rendered from matched viewpoints inside the VR environment (Fig.~\ref{fig:endolumen}). Three viewpoints were drawn from two test scans and selected to illustrate the two structures of interest, namely haustral regions and a polyp-bearing region. This is an illustrative qualitative comparison from selected viewpoints rather than a systematic sampling of the endoluminal surface, and we present it as such.

As shown in Fig.~\ref{fig:endolumen}, the manual reconstruction resolves the richest anatomical detail, with clearly defined haustral folds and mucosal relief. The reconstructions produced by TotalSegmentator and MONAI Auto3DSeg, in contrast, present smooth and largely featureless inner surfaces on which these structures are lost; a virtual observer traversing them encounters little of the anatomical texture required to analyse the colonic wall or to identify lesions, which limits their usefulness for endoluminal inspection. The proposed method recovers substantially more surface structure than either general-purpose baseline, reconstructing visible haustral folds that follow the colonic surface, although some reconstruction artefacts remain.
This distinction is potentially consequential in the polyp viewpoint (Fig.~\ref{fig:endolumen}, middle row): the polyp surface is reconstructed by the proposed method and the manual reference, but is not resolved by either baseline, which render only a smooth wall. Recovering a lesion in this way requires that it lie within an air-filled portion of the lumen; polyps submerged in residual fluid are not resolved by the reconstruction, so lesion visibility depends on local distension and preparation quality. While the proposed reconstruction does not reach the full detail of the manual reference, it approaches it closely and is produced fully automatically at inference, making it a practical candidate basis for immersive navigation. Endoluminal flythroughs of the reconstructions compared in Fig.~\ref{fig:endolumen} are provided as supplementary video material.

We hypothesize that this difference arises primarily from the segmentation target on which the general-purpose models are trained, rather than from a failure of accuracy in the conventional sense. General-purpose organ segmentation frameworks, such as Total Segmentator, label the colon as a single filled structure whose boundary follows the outer wall of the organ, whereas the proposed method delineates the air-filled lumen, so that its boundary follows the air-mucosa interface and wraps around each haustral fold. On a two-dimensional axial slice the two masks appear nearly identical, differing only by the thickness of the colonic wall, which is typically only a few millimeters; however, this is precisely where the haustral folds reside, and it is this boundary region that determines the geometry of the reconstructed surface. Consequently, the two segmentations can achieve comparable coarse overlap while producing markedly different reconstructions: one smooth and unsuitable for immersive inspection, the other anatomically detailed and navigable. 

\section{Discussion}

This work set out to produce colon lumen segmentations accurate enough to support high-fidelity virtual colonoscopy and immersive medical XR, and to establish whether general-purpose segmentation frameworks are adequate for that purpose. The results speak to three questions in turn: how the proposed method compares to general-purpose baselines, whether that difference is meaningful for immersive navigation specifically, and how much annotation effort the approach demands. We discuss each below, followed by the main limitations and their implications.

\textbf{Task-specific lumen segmentation substantially outperforms general-purpose organ models on the boundary accuracy that matters most for surface reconstruction.} The proposed hybrid framework outperformed both TotalSegmentator and MONAI Auto3DSeg across all evaluated metrics, with particularly large improvements on the boundary-based measures (HD95 and ASSD). This gap reflects a fundamental difference in task specificity rather than in model capacity: the baseline frameworks were trained on coarse, organ-level annotations that were never intended to resolve fine luminal structure, whereas the proposed method explicitly targets precise lumen delineation by combining intensity-based air segmentation with a dedicated fluid detection model. That the improvement is disproportionately large on boundary metrics, relative to volumetric overlap, indicates that the advantage lies specifically where it is clinically consequential: at the colonic surface. This is especially pertinent for XR, where the surface is viewed at close range inside a head-mounted display: boundary errors that are negligible in a volumetric overlap score become directly visible geometry to an immersed observer, so sub-millimeter surface accuracy is not a cosmetic refinement but a prerequisite for a faithful reconstruction.

\textbf{This boundary accuracy translates into navigable anatomical detail for immersive XR, which aggregate overlap metrics alone do not capture.} As seen in the endoluminal renderings (Fig.~\ref{fig:endolumen}), the baseline segmentations yield smooth, largely featureless surfaces, while the proposed method recovers visible haustral folds that approach the detail of the manual reference. This distinction is expected to matter directly for XR-based virtual colonoscopy, where the reconstructed surface is the interface the clinician navigates from within: haustral folds are established anatomical landmarks in optical colonoscopy, and in an immersive setting they should provide the orientation and depth cues that support embodied navigation, as well as the surface context against which subtle polyps must be detected. Two segmentations can thus achieve comparable overlap while producing markedly different immersive experiences, one navigable and one largely featureless, which is why lumen-level rather than organ-level segmentation is the appropriate target for medical XR applications. We emphasize that these navigational benefits are, at this stage, a motivated expectation grounded in the reconstructions rather than a measured outcome; quantifying them through an immersive user study, along the lines of usability, cognitive load, and navigation-efficiency evaluations of VR colonoscopy viewers, is a clear next step and the natural bridge from segmentation quality to clinical utility.

\textbf{Adequate fluid segmentation can be achieved with a modest annotation budget, which lowers the barrier to reproducing and extending the approach.} The information gain analysis (Fig.~\ref{fig:inf_gain}) shows that performance for residual fluid segmentation saturates at approximately 30 annotated cases, beyond which additional annotations yield diminishing returns. This is a practically relevant result given the high cost of voxel-level annotation in volumetric medical imaging, since it suggests that extending the method to new cohorts or acquisition protocols may not demand prohibitively large labeling efforts. For medical XR in particular, where deployment may require adaptation to site-specific scanners and preparation protocols, this modest annotation cost makes per-site tuning of the reconstruction pipeline feasible.

\textbf{Several limitations should be acknowledged.} The evaluation was conducted on a relatively small test set of 10 scans, a constraint tied to the cost of producing voxel-level reference annotations, which may limit the generalizability of the reported results. The reference masks were produced by a single annotator, so inter-observer variability was not assessed, and expert review covered a subset of the cases rather than the full dataset. In addition, parts of the pipeline rely on heuristic assumptions and patient-position priors that assume consistent, correctly recorded acquisition settings; under atypical positioning, motion artifacts, or severely collapsed colonic segments, robustness may be reduced.

\textbf{These results indicate that the limited utility of general-purpose masks for virtual colonoscopy is not primarily a matter of accuracy, but of segmentation target.} Organ-level and lumen-level labeling optimize for different surfaces, and only the latter yields reconstructions suitable for immersive endoluminal navigation and computer-aided polyp identification. To our knowledge, this is among the first works to identify this distinction as a specific obstacle for medical XR, and to provide, through a pipeline that is automated at inference and requires only modest annotation, the anatomical foundation on which immersive, XR-based colonoscopy can be built. To support reproducibility and further research, we intend to make our code and dataset publicly available.

\section{Conclusion}

This work addressed the lack of precise, lumen-level colon segmentation needed for high-fidelity virtual colonoscopy. It makes two main contributions: an expert-validated dataset of colon lumen masks derived from a subset of the publicly available TCIA CTC collection, addressing the current scarcity of lumen-level annotations in public resources; and a hybrid segmentation framework, combining intensity-based air segmentation with a dedicated fluid detection model, benchmarked against widely used general-purpose segmentation models. Together, these contributions provide the data and evaluation infrastructure needed to support the development of high-fidelity colon segmentation methods for virtual colonoscopy and related downstream applications.

By recovering fine anatomical detail that general-purpose models omit, the proposed method yields reconstructions suitable for immersive endoluminal navigation and computer-aided polyp identification, providing a foundation for extended reality applications in colorectal screening, education, and diagnosis. Future work will focus on validating the framework on larger and more diverse cohorts, integrating the reconstructed surfaces into an interactive extended reality environment for clinical evaluation.



\bibliographystyle{abbrv-doi}
\bibliography{ref}

@article{Tu_et_al_2026,
  author  = {Tu, J. and Zheng, L. and Yan, L. and others},
  title   = {The global landscape of colorectal cancer incidence and mortality in 2022 and projections to 2045: New estimates from {GLOBOCAN} 2022},
  journal = {Journal of Gastrointestinal Cancer},
  volume  = {57},
  number  = {1},
  pages   = {88},
  year    = {2026}
}

@article{Zheng_et_al_2023,
  author  = {Zheng, S. and Schrijvers, J. J. A. and Greuter, M. J. W. and Kats-Ugurlu, G. and Lu, W. and de Bock, G. H.},
  title   = {Effectiveness of colorectal cancer ({CRC}) screening on all-cause and {CRC}-specific mortality reduction: A systematic review and meta-analysis},
  journal = {Cancers},
  volume  = {15},
  number  = {7},
  pages   = {1948},
  year    = {2023}
}

@article{Nguyen_et_al_2020,
  author  = {Nguyen, L. H. and Goel, A. and Chung, D. C.},
  title   = {Pathways of colorectal carcinogenesis},
  journal = {Gastroenterology},
  volume  = {158},
  number  = {2},
  pages   = {291--302},
  year    = {2020}
}

@article{Cadi_et_al_2025,
  author  = {Cadi, M. and Cuenod, C. A. and Grenier, P. A. and Saltel, A. and Abdulbaki, M. and Manceau, G. and Karoui, M.},
  title   = {{CT} colonography: revisited after 30 years},
  journal = {Insights into Imaging},
  volume  = {16},
  pages   = {160},
  year    = {2025}
}

@article{Obaro_et_al_2019,
  author  = {Obaro, A. E. and Plumb, A. A. and North, M. P. and Halligan, S. and Burling, D. N.},
  title   = {Computed tomographic colonography: how many and how fast should radiologists report?},
  journal = {European Radiology},
  volume  = {29},
  number  = {11},
  pages   = {5784--5790},
  year    = {2019}
}

@book{Bortz_et_al_2023,
  editor    = {Bortz, J. H. and Ramlaul, A. and Munro, L.},
  title     = {{CT} Colonography for Radiographers: A Guide to Performance and Image Interpretation},
  edition   = {2nd},
  address   = {Cham, Switzerland},
  publisher = {Springer Nature Switzerland AG},
  year      = {2023}
}

@article{Ayari_et_al_2025,
  author  = {Ayari, M. and Riahi, S. and Douggui, M. H. and Jomni, T.},
  title   = {Impact of immersive virtual reality during outpatient sedation-free colonoscopy: A randomized prospective controlled study},
  journal = {Health Sciences Reports},
  volume  = {8},
  number  = {4},
  pages   = {e70563},
  year    = {2025},
  doi     = {10.1002/hsr2.70563}
}

@inproceedings{Serras_et_al_2023,
  author    = {Serras, J. and Maciel, A. and Paulo, S. and Moreira, C. and Duchowski, A. and Jorge, J. and Koppe, R.},
  title     = {Development of an immersive virtual colonoscopy viewer for colon growths diagnosis},
  booktitle = {2023 IEEE Conference on Virtual Reality and 3D User Interfaces Abstracts and Workshops (VRW)},
  pages     = {261--262},
  year      = {2023},
  doi       = {10.1109/VRW58643.2023.00038}
}

@article{Cardoso_et_al_2022,
  author  = {Cardoso, M. J. and others},
  title   = {{MONAI}: An open-source framework for deep learning in healthcare},
  journal = {CoRR},
  volume  = {abs/2211.02701},
  year    = {2022}
}

@article{Wasserthal_et_al_2023,
  author  = {Wasserthal, J. and Breit, H.-C. and Meyer, M. T. and Pradella, M. and Hinck, D. and Sauter, A. W. and Heye, T. and Boll, D. T. and Cyriac, J. and Yang, S. and Bach, M. and Segeroth, M.},
  title   = {{TotalSegmentator}: Robust segmentation of 104 anatomic structures in {CT} images},
  journal = {Radiology: Artificial Intelligence},
  volume  = {5},
  number  = {5},
  pages   = {e230024},
  year    = {2023}
}

@article{Devi_Radhakrishnan_2015,
  author  = {Gayathri Devi, K. G. and Radhakrishnan, R.},
  title   = {Automatic segmentation of colon in 3D {CT} images and removal of opacified fluid using cascade feed forward neural network},
  journal = {Computational and Mathematical Methods in Medicine},
  volume  = {2015},
  pages   = {670739},
  year    = {2015},
  note    = {Art. no. 670739}
}

@article{Liu_et_al_2024,
  author  = {Liu, X. and Qu, L. and Xie, Z. and Zhao, J. and Shi, Y. and Song, Z.},
  title   = {Towards more precise automatic analysis: a systematic review of deep learning-based multi-organ segmentation},
  journal = {Biomedical Engineering Online},
  volume  = {23},
  number  = {1},
  pages   = {52},
  year    = {2024}
}

@misc{Smith_et_al_2015,
  author       = {Smith, K. and Clark, K. and Bennett, W. and Nolan, T. and Kirby, J. and Wolfsberger, M. and Moulton, J. and Vendt, B. and Freymann, J.},
  title        = {Data from {CT} Colonography},
  howpublished = {The Cancer Imaging Archive (TCIA)},
  year         = {2015},
  doi          = {10.7937/K9/TCIA.2015.NWTESAY1},
  note         = {Available: \url{https://doi.org/10.7937/K9/TCIA.2015.NWTESAY1}}
}

@misc{who2023colorectal,
  author       = {{World Health Organization}},
  title        = {Colorectal Cancer},
  howpublished = {Fact sheet, \url{https://www.who.int/news-room/fact-sheets/detail/colorectal-cancer}},
  year         = {2023},
  note         = {Accessed 2026-07-08}
}

@article{halligan1999vc,
  title     = {Virtual colonoscopy},
  author    = {Halligan, Steve and Fenlon, Helen M},
  journal   = {BMJ},
  volume    = {319},
  number    = {7219},
  pages     = {1249--1252},
  year      = {1999},
  publisher = {British Medical Journal Publishing Group},
  doi       = {10.1136/bmj.319.7219.1249},
}

@InProceedings{Myronenko18SegResNet,
author="Myronenko, Andriy",
editor="Crimi, Alessandro
and Bakas, Spyridon
and Kuijf, Hugo
and Keyvan, Farahani
and Reyes, Mauricio
and van Walsum, Theo",
title="3D MRI Brain Tumor Segmentation Using Autoencoder Regularization",
booktitle="Brainlesion: Glioma, Multiple Sclerosis, Stroke and Traumatic Brain Injuries",
year="2019",
publisher="Springer International Publishing",
address="Cham",
pages="311--320",
isbn="978-3-030-11726-9"
}

@article{Utano2025,
  author  = {Utano, Kenichi and Aizawa, Masato and Isohata, Noriyuki and Utano, Yuka and Endo, Shungo and Togashi, Kazutomo},
  title   = {The potential of {CT} colonography for colorectal cancer screening in {Japan}},
  journal = {Japanese Journal of Radiology},
  volume  = {43},
  number  = {9},
  pages   = {1417--1426},
  year    = {2025},
  issn    = {1867-108X},
  doi     = {10.1007/s11604-025-01798-2}
}

@article{Chang2018,
  author  = {Chang, Kevin J. and Kim, David H.},
  title   = {{CTC} technique: methods to ensure an optimal exam},
  journal = {Abdominal Radiology},
  volume  = {43},
  number  = {3},
  pages   = {523--538},
  year    = {2018},
  issn    = {2366-0058},
  doi     = {10.1007/s00261-018-1499-y}
}

@misc{Paulo2018,
  author       = {Paulo, Soraia F. and Figueiredo, Nuno and Jorge, Joaquim and Lopes, Daniel S.},
  title        = {{3D} Reconstruction of {CT} Colonography Models for {VR/AR} Applications using Free Software Tools},
  howpublished = {MICCAI Educational Challenge (MEC 2018). \url{https://miccai-sb.github.io/materials.html\#mec2018}},
  year         = {2018},
  note         = {Accessed 2026-07-08}
}

@article{Finocchiaro2026,
  title = {Clinically validated dataset of 435 human colons segmented from CT colonography},
  volume = {13},
  ISSN = {2052-4463},
  url = {http://dx.doi.org/10.1038/s41597-025-06518-z},
  DOI = {10.1038/s41597-025-06518-z},
  number = {1},
  journal = {Scientific Data},
  publisher = {Springer Science and Business Media LLC},
  author = {Finocchiaro,  Martina and Stern,  Ronja and Vilhelmsborg,  Rikke and Smith,  Abraham George and Petersen,  Jens and Cold,  Kristoffer and Konge,  Lars and Erleben,  Kenny and Ganz,  Melanie},
  year = {2026},
  month = Jan 
}

@article{Paulo2022,
  title = {Controlling camera movement in VR colonography},
  volume = {26},
  ISSN = {1434-9957},
  url = {http://dx.doi.org/10.1007/s10055-021-00620-4},
  DOI = {10.1007/s10055-021-00620-4},
  number = {3},
  journal = {Virtual Reality},
  publisher = {Springer Science and Business Media LLC},
  author = {Paulo,  Soraia F. and Medeiros,  Daniel and Lopes,  Daniel and Jorge,  Joaquim},
  year = {2022},
  month = Jan,
  pages = {1079–1088}
}
\end{document}